\documentclass{article}
\usepackage{microtype,graphicx,booktabs}
\usepackage[hyperfootnotes=false]{hyperref}

\usepackage[preprint]{icml2027}
\usepackage{amsmath,amssymb,tabularx,array,url}
\makeatletter
\renewcommand{\ICML@preprint}{\textit{Preprint.}}
\makeatother
\icmltitlerunning{PRIORA: Integrating Multimodal Reasoning and Learned Action Priors}
\begin{document}
\twocolumn[
\icmltitle{PRIORA: Integrating Multimodal Reasoning and\texorpdfstring{\\}{ }Learned Action Priors for Generalist Robot Manipulation}
\begin{icmlauthorlist}
\icmlauthor{Yuanzhe Ni}{sjtu}
\icmlauthor{Zhangzheng Tu}{sjtu}
\icmlauthor{Yao Mu}{sjtu}
\end{icmlauthorlist}
\icmlaffiliation{sjtu}{Shanghai Jiao Tong University, Shanghai, China}
\icmlcorrespondingauthor{Yao Mu}{muyao@sjtu.edu.cn}
\icmlkeywords{robot-use-agents, vision-language-action models, robot manipulation}
\vskip 0.3in
]
\hypersetup{pdftitle={PRIORA: Integrating Multimodal Reasoning and Learned Action Priors for Generalist Robot Manipulation},pdfauthor={\icmlfullauthorlist},pdfsubject={Robot manipulation with multimodal reasoning and learned action priors}}
\printAffiliationsAndNotice{\raggedright}
\raggedbottom
\clubpenalty=10000
\widowpenalty=10000
\begin{abstract}
Robot-use-agents (RUAs) built on multimodal large language models (MLLMs) can reason about tasks and generate control programs. However, manipulation tasks often involve complex physical interactions that are difficult to specify explicitly in natural language or code. Action foundation models learn such behaviors from interaction data but may struggle with complex task reasoning and failure recovery. We introduce PRIORA, a RUA harness built around an MLLM. PRIORA integrates multimodal reasoning and learned action priors through a shared action interface. Motion proposals from the action foundation model serve both as executable trajectories and as a basis for the MLLM's own action reasoning and generation. Using multimodal action representations, external tools, and skills, the agent iteratively reasons over candidate motions in the context of the observed environment. It selectively retains, refines, or replaces proposed actions and dynamically adapts language instructions to guide subsequent action generation. With GPT-6.3 Astra and WALL-OSS 1.0 Lite, PRIORA-Full averages \textbf{85.28\%} success across RoboDojo's five capability dimensions and exceeds 80\% on 34 of 42 tasks. Across the four non-Open dimensions, mean success rates are \textbf{89.31\%} for PRIORA-Full and \textbf{85.42\%} for PRIORA-RGB, a variant designed for the RoboDojo Agent Track. Code is available at \mbox{\small\url{https://github.com/EchO-NN/PRIORA}}.

\end{abstract}
\section{Introduction}
\label{sec:introduction}

Multimodal large language models (MLLMs) enable robot-use-agents (RUAs) to interact with physical environments through visual reasoning, tool use, and execution feedback. Approaches based on Code as Policies (CaP) allow RUAs to construct perception and control programs at inference time, providing access to geometric computation and closed-loop control without training a separate policy for each task \citep{codeaspolicies,openrua,pyrua_lean,hexashell}. However, understanding what a robot should accomplish does not necessarily imply knowing how to generate the motions required to accomplish it. Although explicit geometric reasoning can specify many manipulation behaviors, complex physical interactions often involve coordinated motions that are difficult to formulate through language or control programs alone.

Vision-language-action models (VLAs) and world-action models (WAMs) offer a complementary source of manipulation knowledge. By learning from robot demonstrations and other physical interaction data, these action foundation models acquire priors over robot motion and object interactions \citep{rt2,pi05,dreamzero}. They can generate manipulation behaviors without requiring an explicit description of the underlying motion patterns. However, learned action generation alone may be insufficient for reasoning over complex task dependencies, tracking objects under occlusion, and identifying and recovering from execution failures. Fine manipulation may also require local corrections that a learned policy cannot reliably provide \citep{xharness,interactvla}. In contrast, MLLMs have broad visual and semantic generalization capabilities and can reason about task requirements and plan their actions. With access to interaction history and external tools, they can gather additional evidence, identify execution errors, and adapt their behavior to changing physical conditions. These complementary capabilities motivate us to investigate how action foundation models and MLLMs can be integrated to exploit their respective strengths in agentic robotic manipulation.

Several studies have explored this direction by incorporating pretrained action foundation models into RUAs, either as callable policies or through action supervision and intervention at inference time \citep{pyrua_lean,gptaspolicy,interactvla,xharness}. However, combining models with complementary capabilities does not necessarily improve manipulation performance. In Astranomy, \citet{astranomy} evaluate two Codex-based configurations of GPT-6 Astra on RoboLab-120. When Astra reviews a WAM's action proposals and intervenes as needed (Orchestrated Policy), the success rate is 66.5\%. It reaches 74.8\% when Astra generates the actions itself (Agentic Policy). This gap motivates us to examine how the two models can work together during action generation. Learned action priors can directly provide complex motions that an MLLM may struggle to formulate explicitly. They can also inform motion refinement and alternative action generation. In turn, MLLMs can reason about how to use these priors given the task objective and the evolving physical state. The question is how to coordinate the two types of models so that their strengths complement each other throughout manipulation.

Such coordination requires the agent to relate a proposed motion to the observed environment and the intended manipulation outcome. Numerical action sequences alone make it difficult for an MLLM to use its visual reasoning capabilities to understand these relationships. Projecting the proposed fingertip trajectories onto current camera images lets the agent see how the grippers would move relative to objects in the scene. The current and target end-effector poses specify the direction and distance of travel as well as the change in orientation. The agent can invoke tools and skills as needed to gather additional observations and perform spatial computations. For fine manipulation, alignment guides show the offset in the image between a projected point on a fingertip or grasped object and the center of the target region. The agent can iteratively gather evidence, evaluate proposed motions, and revise its decisions before execution. Subsequent physical feedback allows it to assess the actual outcomes and adapt its behavior.

We introduce \textbf{PRIORA}, a RUA harness that integrates learned action generation with multimodal reasoning and explicit geometric control. PRIORA establishes a shared action interface through which an action foundation model and an MLLM can both contribute to robot control. Rather than invoking the action foundation model only as an independent skill, PRIORA incorporates its motion proposals into the agent's reasoning and decision-making process. The agent assesses candidate motions and observed execution outcomes to selectively retain, refine, or replace learned actions. It can also adapt the language instruction conditioning the action foundation model according to task progress and the inferred intent of its proposals. Through this bidirectional interaction, PRIORA coordinates the complementary capabilities of both models during closed-loop manipulation without updating their parameters.

We use GPT-6.3 Astra as the MLLM and WALL-OSS 1.0 Lite \citep{walloss} as the action foundation model. We evaluate PRIORA-Full on 42 RoboDojo tasks \citep{robodojo}, ranging from simple pick-and-place operations to complex bimanual manipulation. It averages 85.28\% success across five dimensions and exceeds 80\% on 34 tasks. To meet the revised observation requirements of the Agent Track \citep{robodojoAgentRules}, we also evaluate PRIORA-RGB without access to simulator depth or fingertip contact forces. On the 34 non-Open tasks, our local evaluations yield mean success rates of 89.31\% for PRIORA-Full and 85.42\% for PRIORA-RGB across the four dimensions.

\begin{figure*}[!t]
  \centering
  \includegraphics[width=\textwidth]{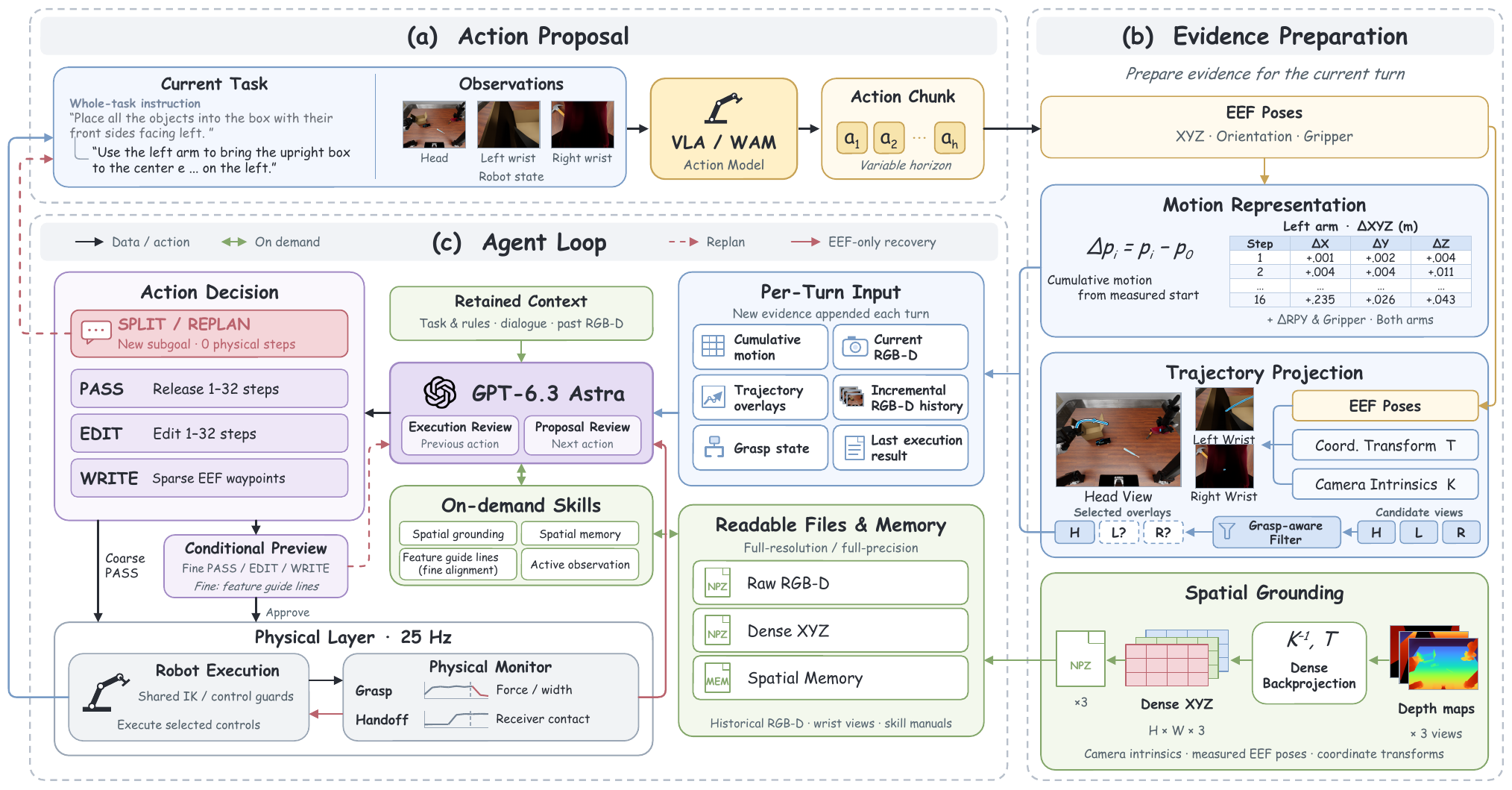}
  \caption{\textbf{How PRIORA coordinates reasoning and action generation.}
  (a) The action model proposes a motion under the active instruction. WALL predicts 32 steps per query.
  (b) The agent sees where the fingertips would move in the current scene and how far each wrist would translate and rotate.
  (c) The agent can change the instruction and inspect a new proposal before the robot moves. It can also retain, edit, or replace the motion. After execution, the agent checks the outcome against the task.}
  \label{fig:overview}
\end{figure*}

\section{Related Work}
\label{sec:related}

\paragraph{RUAs and programmatic control.}
Code as Policies lets language models write closed-loop controllers \citep{codeaspolicies}. OpenRUA uses general-purpose coding agents as zero-shot visuomotor policies in simulation \citep{openrua}. JustRUA studies how scene geometry and action representations affect manipulation \citep{justrua}. HexaShell shares perception and control tools across robots \citep{hexashell}. Complex interactions involving contact and coordination can still be difficult to specify in code.

PyRUA-Lean reduces model calls by checking and retrying actions within Python programs. It also lets the agent call VLA policies as action primitives \citep{pyrua_lean}. X-Harness studies how to combine geometric control with pretrained policies \citep{xharness}. The agent must decide what to delegate and when \citep{xu2026observation}. If a skill exposes only the outcome, the agent may discover an error too late to recover \citep{interactvla}.

\paragraph{Action foundation models.}
VLAs predict actions from images and instructions \citep{rt2,pi05,walloss}, while WAMs such as DreamZero jointly model future observations and actions \citep{dreamzero}. Performance depends on task demands and can degrade under distribution shifts \citep{xharness,interactvla}. A policy can respond to language without following the instruction \citep{langgap,languagegrounding}. Naming a different object can change action predictions while the robot still reaches for the original target \citep{jiang2026groundinggap}. Specifying how to move does not consistently improve success \citep{howlevelvla}.

\paragraph{Coordination of reasoning and action models.}
In Astranomy, the agent can edit a WAM proposal or supply end-effector targets directly \citep{astranomy}. InteractVLA uses trajectory reprojections to diagnose spatial errors and gradients to steer a VLA toward a revised target pose \citep{interactvla}. PRIORA builds on the synchronous action review protocol of GPT-as-Policy, whose hybrid controller keeps the action model's instruction fixed \citep{gptaspolicy}. In PRIORA, the agent can execute or edit a proposal, or use it to plan a new motion. It can also revise the instruction based on the proposal and execution feedback.

\section{Method}
\label{sec:method}
\newcommand{\prioract}[1]{\mbox{\small #1}}

\subsection{Problem Formulation and Overview}
\label{sec:overview}

Given a natural-language task $L$, observations $o_t$, and robot state $s_t$, we study how an MLLM $\pi_{\mathrm G}$ and an action foundation model $\pi_{\mathrm A}$ can jointly control a robot without updating either model. Both can generate actions. Let $t_k$ be the physical control step at decision $k$ and $h_k$ the interaction history up to that step. A hybrid policy $\pi_{\mathrm H}$ selects a sequence of actions $A_k$ for execution,
\begin{equation}
 A_k=\pi_{\mathrm H}(L,o_{t_k},s_{t_k},h_k;\pi_{\mathrm G},\pi_{\mathrm A}).
 \label{eq:hybrid_policy}
\end{equation}
Our goal is to design $\pi_{\mathrm H}$ to improve task success within a fixed budget of control steps.

PRIORA is a robot-use-agent (RUA) harness built around the MLLM. Both models share an end-effector (EEF) action interface. A trajectory from the action model can drive the robot directly or inform a motion that the agent constructs itself.

The action model proposes a trajectory under the current instruction (Figure~\ref{fig:overview}a). PRIORA projects the fingertip paths onto the scene and describes how far and in which direction each wrist would move and rotate (Figure~\ref{fig:overview}b). The agent infers the intended interaction and assesses the outcome of the previous motion before deciding whether to keep, edit, or replace the proposal (Figure~\ref{fig:overview}c). It can gather more observations or change the instruction and inspect a new proposal before the robot moves. During execution, the controller can interrupt a grasp or handoff and return control to the agent for an immediate correction.

\subsection{Action Proposal}
\label{sec:prior_generation}

The agent can revise the instruction while the robot remains still. Let $r$ index queries at step $t_k$, $\ell_k^{(r)}$ denote the active instruction, and $m_k$ denote the action model's episodic memory before the first query at that step. The action model predicts $H$ bimanual EEF targets from the multiview RGB observations, robot state, instruction, and memory,
\begin{equation}
 C_k^{(r)}=\pi_{\mathrm A}\bigl(o_{t_k}^{\mathrm{RGB}},s_{t_k},\ell_k^{(r)},m_k\bigr)
 \in\mathbb{R}^{H\times16}.
 \label{eq:proposal}
\end{equation}
Each step specifies a 3D wrist position, a unit quaternion, and a gripper opening for each arm. Both models specify absolute targets in the environment frame, so the agent can retain parts of a proposal and modify others directly. The first query uses the full task instruction $\ell_0^{(0)}=L$. Later queries can use more specific subtask instructions.

For RoboDojo, we use the benchmark checkpoint of WALL-OSS 1.0 Lite \citep{walloss} as $\pi_{\mathrm A}$. WALL receives RGB images from the head and both wrists, maintains a separate keyframe memory for each episode, and predicts $H=32$ steps per query.

\subsection{Evidence Preparation}
\label{sec:evidence}

\paragraph{Fingertip trajectory projection.}
To infer which object a proposal targets and what the robot would do with it, the agent needs to relate fingertip motion and gripper timing to the scene. We compute fingertip positions from each proposed wrist pose, gripper opening, and gripper geometry. A fingertip at homogeneous position $\bar f_j^E$ in the environment frame at step $j$ projects into camera $C$ as
\begin{equation}
 \tilde u_j\propto K_C\bigl[T_{EC}^{-1}\bar f_j^E\bigr]_{1:3},
 \label{eq:project}
\end{equation}
where $K_C$ is the intrinsic matrix and $T_{EC}$ maps camera coordinates to the environment frame. We use the camera pose at the current observation for the entire trajectory. Arrows show motion direction. Cyan and orange traces indicate closed and open gripper commands, respectively.

\paragraph{View selection.}
We always retain the head-camera overlay and select each wrist overlay independently. With the gripper open, we omit a nearly stationary wrist view to save visual tokens. We also omit a view if the projected fingertips leave the frame. While the arm is moving, the wrist camera may still face an unrelated object. The agent could mistake it for the target or take the clipped path for a completed motion. We retain the view if the gripper closes within the proposal and the projected fingertip midpoint lies in the image at closure. We always retain the view of an already closed gripper. It lets the agent inspect the grasp, track a held object, or assess contact even when the fingers hold nothing.

\paragraph{Relative motion.}
Different 3D trajectories can have similar 2D projections. We supplement the overlays with structured text that describes translations by direction and distance and rotations by axis and angle. This choice lets the MLLM relate the motion to spatial concepts expressed in natural language. For each arm, we express every wrist target $(p_j,R_j)$ relative to the same measured pose $(p_0,R_0)$ at the start of the chunk,
\begin{equation}
 \Delta p_j=p_j-p_0,\qquad \Delta R_j=R_jR_0^\top.
 \label{eq:relative_pose}
\end{equation}
The text gives the displacement along the environment axes in meters, the relative rotation as fixed-axis XYZ Euler angles in degrees, and the gripper command at each step. The controller uses the absolute poses for execution.

\paragraph{Spatial grounding.}
PRIORA backprojects each of the three depth maps in a single batch and stores the 3D surface coordinates for all valid pixels in a dense XYZ array aligned with the original RGB image (Appendix~\ref{app:spatial}). The MLLM can look up a surface point by pixel and compare it with the proposed fingertip positions in the same frame without computing each backprojection itself.

\subsection{Agent Loop}
\label{sec:coordination}

The agent decides what else to observe, how to use the proposal, and when to move. A single decision can involve several tool calls and several proposals. For RoboDojo, we use GPT-6.3 Astra with the \texttt{xhigh} reasoning setting as $\pi_{\mathrm G}$.

\paragraph{Per-turn inputs.}
The first decision starts with the initial observation and the first proposal. After each completed motion, the controller returns the new history frames, execution result, current observation, and next proposal together (Table~\ref{tab:inputs}). The agent also receives the robot state and uses the measured wrist poses to interpret Equation~\eqref{eq:relative_pose}.

\begin{table}[!tb]
 \caption{\textbf{Per-turn input in Figure~\ref{fig:overview}c.} The first turn has no previous execution result. Each history frame enters the conversation once.}
 \label{tab:inputs}
 \centering\small
 \setlength{\tabcolsep}{3.5pt}
 \renewcommand{\arraystretch}{1.07}
 \begin{tabularx}{\columnwidth}{@{}>{\raggedright\arraybackslash}p{.285\columnwidth}>{\raggedright\arraybackslash}X@{}}
 \toprule
 \textbf{Input} & \textbf{Information available to the agent} \\
 \midrule
 Cumulative motion & Wrist displacement and rotation from the measured start, plus gripper commands.\\[2pt]
 Current RGB-D & Head-camera RGB image and aligned depth preview.\\[2pt]
 Trajectory overlays & Head view by default and selected wrist overlays on request.\\[2pt]
 Incremental RGB-D history & New head-camera RGB frames at 2\,Hz, with depth available on request.\\[2pt]
 Grasp state & Finger joint positions, velocities, and normal contact forces for both grippers.\\[2pt]
 Last execution result & Control mode, steps executed, gripper commands, and interruptions.\\
 \bottomrule
 \end{tabularx}
\end{table}

The original task instruction, task description, scoring rules, dialogue, and tool calls persist across subtask changes. The agent can revisit earlier RGB-D observations from the episode to check progress against the full task.

For each camera and control step, the agent can locate raw RGB-D images, calibration data, and dense XYZ arrays through the index in \texttt{workspace.json}. It can consult skill manuals, inspect past actions in \texttt{history.json}, and read spatial notes in \texttt{SPATIAL\_MEMORY.md}. It can also save image patches with their 3D coordinates and timestamps.

\paragraph{Tool use and iterative reasoning.}
Following the synchronous review protocol of GPT-as-Policy \citep{gptaspolicy}, the agent examines the incremental RGB-D history to track how the grippers and objects moved relative to one another. It combines this history with the current observation, grasp state, and execution result to assess the previous motion. It then infers the intent of the next proposal from the cumulative wrist motion, fingertip overlays, and gripper timing. After a missed grasp, the agent can accept a proposal that realigns the gripper for another attempt. If the proposal would take the empty gripper to the destination, the agent can intervene before it moves.

Within a turn, the agent can repeatedly query geometry, recall local observations, obtain a new view, and inspect alignment guides (Appendix~\ref{app:tools}). After each call it can gather more evidence or select a motion. It can also execute just the approach and reassess alignment closer to the target. During insertion, the tip and opening can coincide in the head image while still being far apart in depth. The agent can query both surfaces and check their relative positions in a wrist view. If the gripper occludes the opening, the agent can retrieve an earlier patch and check whether the object has since moved.

If alignment remains unclear, the agent can move the free arm to bring both features into its wrist camera's field of view. The agent inspects the live image and adjusts or accepts the view. To limit the effect of this auxiliary motion on WALL's proposals, PRIORA saves the observing arm's joint state, EEF pose, and wrist image before its first move. Once the agent accepts the view, WALL receives these saved inputs for the observing arm and current inputs for the working arm. Of the two proposed trajectories, the controller retains only the working arm's motion. It holds the observing arm at the acquired pose and gripper opening until the agent changes or releases the view.

\paragraph{Action decisions and instruction updates.}
The agent can change the motion or the instruction that led to it (Table~\ref{tab:actions}). During ordinary proposal review, the controller permits \prioract{EDIT} or \prioract{WRITE} only if the agent identifies a failure in the previous execution or a mismatch between the proposed motion and the current subgoal. Uncertainty alone does not authorize a takeover.

\begin{table}[!tb]
 \caption{\textbf{Action decisions and instruction updates.} The first three choices specify a motion. The last two request a new proposal through the same instruction interface. The prefix length satisfies $1\le n\le H$.}
 \label{tab:actions}
 \centering\small
 \setlength{\tabcolsep}{3pt}
 \renewcommand{\arraystretch}{1.08}
 \begin{tabularx}{\columnwidth}{@{}l>{\raggedright\arraybackslash}X>{\raggedright\arraybackslash}p{.35\columnwidth}@{}}
 \toprule
 \textbf{Choice} & \textbf{Agent decision} & \textbf{Before execution}\\
 \midrule
 PASS & Keep the first $n$ steps unchanged. & Preview for fine operations.\\[2pt]
 EDIT & Correct the first $n$ steps gradually. & Preview the edited trajectory.\\[2pt]
 WRITE & Specify a goal or sparse waypoints. & Time, check, and preview the path.\\
 \midrule
 SPLIT & Select a subtask of the full task. & Generate a proposal for the subtask.\\[2pt]
 REPLAN & Revise the current subtask. & Regenerate under the new instruction.\\
 \bottomrule
 \end{tabularx}
\end{table}

The agent can preserve a suitable approach direction and correct a misplaced contact point without changing the instruction. For a translation $\delta p$ in meters and a rotation vector $\delta\omega$ in radians, both in the environment frame, \prioract{EDIT} applies a fraction $j/n$ of the correction at each step $j=1,\ldots,n$,
\begin{equation}
 p'_j=p_j+\tfrac{j}{n}\delta p,\quad
 R'_j=\exp\!\bigl(\tfrac{j}{n}[\delta\omega]_\times\bigr)R_j,
 \label{eq:edit}
\end{equation}
where $[\cdot]_\times$ denotes the skew-symmetric cross-product matrix. A gripper override takes effect at the first step. When the entire path needs to change, the agent can use \prioract{WRITE} to supply its own EEF goal or intermediate waypoints.

The agent can change the subtask if the proposal targets the wrong object, skips a prerequisite, or repeats a completed stage. In Figure~\ref{fig:overview}a, it can ask the left arm to center the box before asking the right arm to place a shoe inside, toe pointing left. The controller discards the unexecuted proposal $C_k^{(r)}$. The action model generates $C_k^{(r+1)}$ using the new instruction $\ell_k^{(r+1)}$, the same observation, and the memory $m_k$ from before the first query at $t_k$. The agent can inspect how the revised instruction changes the motion before the robot moves.

\paragraph{Pre-execution review and alignment.}
The overlays in Figure~\ref{fig:overview}b show the original proposal. A coarse \prioract{PASS} can proceed after the initial review. For a fine \prioract{PASS} and for every \prioract{EDIT} or \prioract{WRITE}, the controller fixes the exact EEF sequence selected for execution and projects it again. The agent can approve that sequence or revise it and inspect a new preview.

For insertion, the tip of a held object may be offset from the gripper center. The agent marks the tip and the target region. The controller obtains the tip's homogeneous position $\bar x_0$ from depth. Let $T_0$ and $T_j$ map wrist coordinates to the environment frame at the measured start and at step $j$. Assuming the object remains fixed relative to the gripper during the preview, its tip follows
\begin{equation}
 \bar x_j=T_jT_0^{-1}\bar x_0.
 \label{eq:feature}
\end{equation}
The controller projects this point using Equation~\eqref{eq:project}. At the intended contact step $j^\star$, a guide line connects the projection $u_{j^\star}$ to the target center $c$, showing the pixel offset $c-u_{j^\star}$. The agent can also mark an approach axis. If the projection misses the target region, the controller rejects the motion and the agent must revise it or obtain another view. Execution feedback establishes whether contact occurred.

\paragraph{Execution and physical supervision.}
The same controller converts EEF targets from either model into joint commands using cuRobo inverse kinematics \citep{curobo} and executes them at 25\,Hz. For \prioract{WRITE}, it allocates travel and settling time within the remaining budget and checks reachability and collision constraints before moving. If a check fails, the agent can revise the waypoints at the same control step (Appendix~\ref{app:control}).

Contact can change even after a trajectory passes geometric review. If a chunk runs open loop, the next agent decision may come too late to intervene. The agent can enable grasp monitoring on either or both arms and request handoff supervision. The controller reads the X5 grippers' fingertip normal forces and finger positions at 25\,Hz without calling the MLLM at every step. After each step, a drop in contact force or further closure after stable finger spacing triggers an alarm if it meets the criteria in Appendix~\ref{app:grasp}. To prevent premature release during a handoff, the controller permits the donor to open only after three consecutive measurements confirm stable forces and finger spacing on the receiving gripper. A grasp alarm or blocked handoff interrupts the chunk. The controller returns the latest observation and the reason for the interruption to the MLLM, which issues a \prioract{WRITE} correction before the next action model query. The controller checks and previews this correction before execution.

The controller records new observations in the episode history after each motion. If the simulator acknowledges $d_k$ control steps, then $t_{k+1}=t_k+d_k$, including for active observation and interrupted motions. Algorithm~\ref{alg:priora} in Appendix~\ref{app:loop} gives the full decision and execution loop.

\section{Experiments}
\label{sec:experiments}

We evaluate PRIORA on RoboDojo \citep{robodojo} and use execution logs to study how the MLLM and the action foundation model share control within an episode.

\subsection{Evaluation Protocol}
\label{sec:setup}

Both configurations of PRIORA use GPT-6.3 Astra and WALL-OSS 1.0 Lite with fixed weights. We evaluate \textbf{PRIORA-Full} on all 42 tasks using RGB-D observations and fingertip contact forces. We designed \textbf{PRIORA-RGB}, a restricted version of Full, to meet the revised observation rules of the RoboDojo Agent Track \citep{robodojoAgentRules}. It cannot read simulator depth or fingertip forces. When the controller commands the gripper to close, RGB monitors grasps and handoffs using the publicly available gripper opening. We evaluate it on the 34 non-Open tasks because the track excludes Open from its average.

For 3D queries, PRIORA-RGB uses BennuFork's FT7 checkpoint of Depth Anything 3 \citep{lin2025depthanything3,roboscience2026ft7}. FT7 estimates metric depth from synchronized RGB images from the head and both wrists, together with the two end-effector poses. Its fine-tuning data include exploration frames from all layouts of RoboDojo seed~0 and layouts 0--7 of seed~1. We keep FT7 fixed and use evaluation seed~2 for PRIORA-RGB (Appendix~\ref{app:rgb_protocol}).

We report 15 episodes per task for each configuration. We average task success rates within each dimension and give equal weight to each dimension. We compare the two configurations by task because their layouts are unpaired.

\begin{table*}[!t]
\caption{\textbf{RoboDojo success rates (\%).} Non-Open and All average four and five dimensions, respectively. Within each group, rows are sorted by increasing Non-Open success rate. Bold values mark column maxima. RSI denotes automated improvement across episodes, including during development. In the $\ast$ column, $\checkmark$ marks a rule difference flagged by RoboDojo and $\checkmark^{\dagger}$ one we identified under the revised Agent Track rules. We recompute means for independent reports ($^{\mathrm{p}}$) from counts or dimension rates (Appendix~\ref{app:sources}). Both PRIORA results are local.}
\label{tab:main}
\centering\small
\setlength{\tabcolsep}{1.45pt}
\renewcommand{\arraystretch}{1.035}
\begin{tabular*}{\textwidth}{@{\extracolsep{\fill}}lllccrrrrrrr@{}}
\toprule
System & Architecture & Agent model & RSI & $\ast$ & Gen. & Prec. & Long-H. & Mem. & Open & \textbf{Non-Open} & All\\
\midrule
$\pi_{0.5}$ & VLA & --- & --- & --- & 8.17 & 5.50 & 14.67 & 4.67 & 1.67 & 8.25 & 6.93\\
WALL-OSS-1.0-lite & VLA & --- & --- & --- & 37.94 & 29.08 & 32.25 & 33.22 & 19.58 & 33.12 & 30.42\\
Era0 & VLA & --- & --- & --- & 41.67 & 36.08 & 39.67 & 56.33 & 19.17 & 43.44 & 38.58\\
Logic-S0.5 & WAM & --- & --- & --- & 39.33 & 37.33 & 44.92 & 67.00 & 23.17 & 47.15 & 42.35\\
\midrule
InteractVLA$^{\mathrm{p}}$ & Agent + VLA & GPT-6.1 Sol &  & --- & 26.00 & 8.30 & 12.50 & 22.20 & 39.60 & 17.25 & 21.72\\
GPT-6 Astra & Agent & GPT-6 Astra &  &  & 30.50 & 4.00 & 8.25 & 38.67 & --- & 20.36 & ---\\
PhysicalRSI & Agent + VLA & GPT-6 Astra & $\checkmark$ & $\checkmark$ & 15.62 & 32.50 & 37.33 & 46.56 & --- & 33.00 & ---\\
WorldScape-R$^{2}$SI & Agent + WAM & GPT-6 Astra & $\checkmark$ & $\checkmark$ & 35.83 & 15.50 & 34.25 & 63.67 & --- & 37.31 & ---\\
PyRUA-Lean & Agent & GPT-6 Astra &  & $\checkmark$ & 43.17 & 38.25 & 43.75 & 68.33 & --- & 48.37 & ---\\
SenseNova-RoboRSI & Agent + VLA & GPT-6 Astra & $\checkmark$ & $\checkmark$ & 48.84 & 32.00 & 52.50 & 63.33 & --- & 49.17 & ---\\
InteractVLA + RSI$^{\mathrm{p}}$ & Agent + VLA & GPT-6 Astra & $\checkmark$ & $\checkmark^{\dagger}$ & 52.78 & 39.58 & 45.83 & 63.89 & 41.67 & 50.52 & 48.75\\
PreFlight$^{\mathrm{p}}$ & Agent + VLA & GPT-Astra-Medium &  & --- & 47.92 & 47.50 & 52.50 & 61.67 & 63.75 & 52.40 & 54.67\\
GO-3 Nano Preview & Agent + WAM & Qwen 3.5-2B & $\checkmark$ & $\checkmark$ & 33.67 & 76.00 & 53.50 & 63.67 & --- & 56.71 & ---\\
X-Harness (offline)$^{\mathrm{p}}$ & Code + VLA & Fixed code & $\checkmark$ & $\checkmark^{\dagger}$ & 63.33 & 56.25 & 43.75 & 70.00 & 51.88 & 58.33 & 57.04\\
X-Harness (rescue)$^{\mathrm{p}}$ & Agent + VLA & VLM pool & $\checkmark$ & $\checkmark^{\dagger}$ & 69.58 & 60.63 & 46.25 & 73.33 & 61.25 & 62.45 & 62.21\\
PyRUA-REAL & Agent & GPT-6 Astra & $\checkmark$ & $\checkmark$ & 55.33 & \textbf{92.00} & 73.00 & 86.67 & --- & 76.75 & ---\\
Mibot-RUA & Agent & GPT-6 Astra & $\checkmark$ & $\checkmark$ & 69.84 & 73.50 & 77.00 & 97.00 & --- & 79.33 & ---\\
PyRUA-RSI (seed 0)$^{\mathrm{p}}$ & Agent (offline) & Fixed code & $\checkmark$ & $\checkmark^{\dagger}$ & 72.33 & 83.50 & 80.00 & 95.00 & \textbf{83.25} & 82.71 & 82.82\\
HexaShell & Agent & GPT-6.2 Astra &  & $\checkmark$ & 80.00 & 84.00 & \textbf{86.75} & \textbf{99.33} & --- & 87.52 & ---\\
\midrule
\textbf{PRIORA-RGB} & Agent + VLA & GPT-6.3 Astra &  &  & 93.89 & 72.50 & 77.50 & 97.78 & --- & 85.42 & ---\\
\textbf{PRIORA-Full} & Agent + VLA & GPT-6.3 Astra &  & $\checkmark^{\dagger}$ & \textbf{96.67} & 80.83 & 84.17 & 95.56 & 69.17 & \textbf{89.31} & \textbf{85.28}\\
\bottomrule
\end{tabular*}
\end{table*}

\subsection{Performance Across Tasks}
\label{sec:main_results}

Full averages 85.28\% across all five dimensions and exceeds 80\% success on 34 of 42 tasks (Table~\ref{tab:main}). On the 34 shared tasks, Full and RGB average 89.31\% and 85.42\% across four dimensions. They exceed 80\% success on 30 and 24 of these tasks, respectively. The two configurations differ most in Precision. Full succeeds in 97 of 120 episodes and RGB in 87, putting RGB 11.50 percentage points below HexaShell. Full averages 69.17\% on Open, where tool storage and language-guided pouring account for 27 of 37 failures. Table~\ref{tab:bytask} reports the results for each task.

PRIORA's largest lead over the baselines is in Generalization. Full and RGB achieve 96.67\% and 93.89\%, respectively. HexaShell, the strongest baseline on this dimension, achieves 80.00\% (Table~\ref{tab:main}). Just two of the 12 tasks account for 80\% of the gap between RGB and HexaShell. On laptop and headphone storage, RGB achieves 80.00\% success compared with 10.00\% for HexaShell. On object packing, the corresponding rates are 93.33\% and 30.00\% \citep{robodojo2026dec}.

The goals of both tasks are easy to state, but the motions are difficult to specify in language or code. The robot must coordinate both hands to turn the laptop upright and lower it into the stand. As the box fills, the robot must adapt its grasp and placement path to each object's shape and the remaining space. The execution logs suggest how the VLA's action priors may help. In 25 of the 26 successful RGB episodes on these tasks, the agent combines unmodified WALL trajectories with direct end-effector control. Unmodified trajectories account for 75.51\% of all control steps in the 26 episodes (Appendix~\ref{app:sources}). The agent can thus adjust the motion without specifying the entire trajectory itself.

\subsection{How the Models Share Control}
\label{sec:action_sources}

\begin{figure}[!tb]
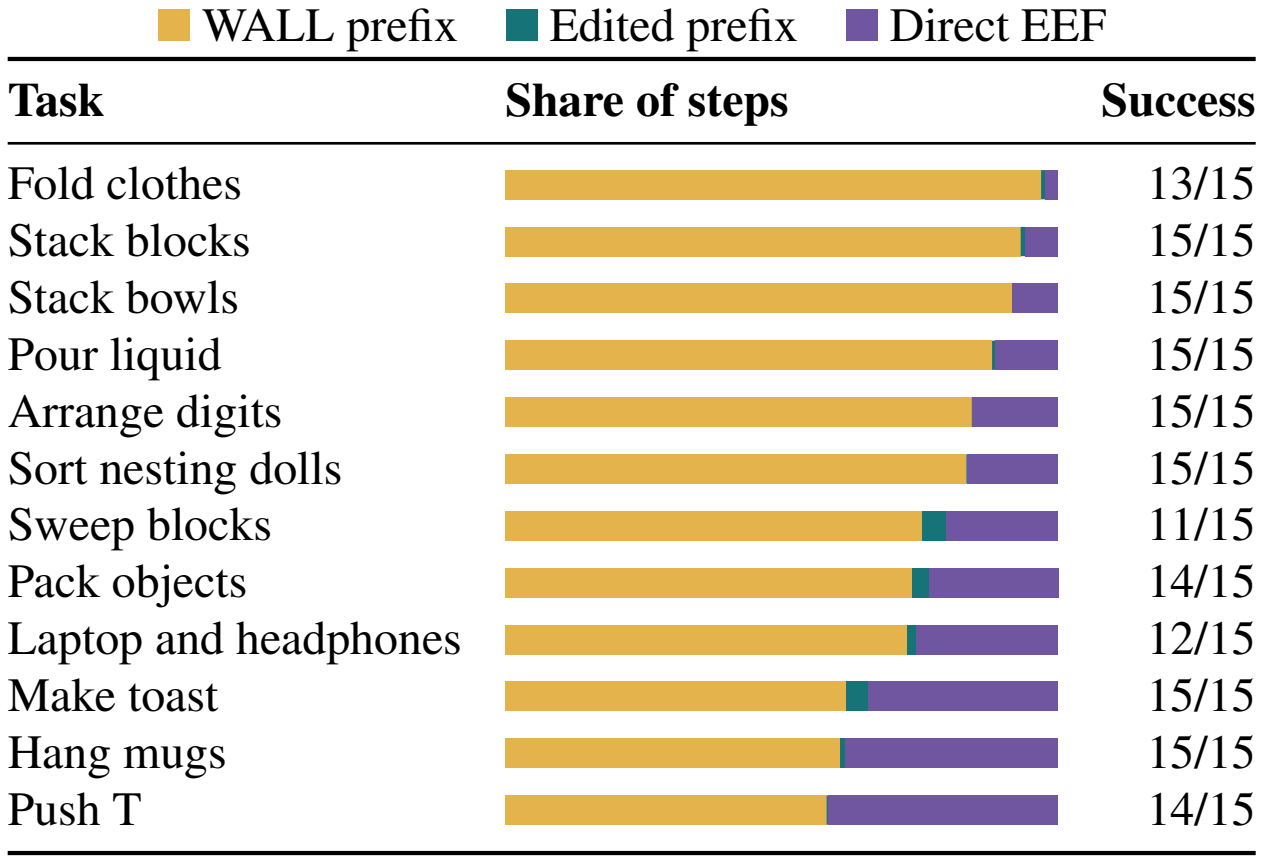

\centering
\definecolor{mixPass}{HTML}{E4B34C}
\definecolor{mixEdit}{HTML}{167377}
\definecolor{mixDirect}{HTML}{7056A1}
\newcommand{\mixkey}[1]{\textcolor{#1}{\rule{6pt}{6pt}}}
\newcommand{\mixbar}[3]{\textcolor{mixPass}{\rule{#1pt}{5.5pt}}\textcolor{mixEdit}{\rule{#2pt}{5.5pt}}\textcolor{mixDirect}{\rule{#3pt}{5.5pt}}}
\small
\mixkey{mixPass}~WALL prefix\quad \mixkey{mixEdit}~Edited prefix\quad \mixkey{mixDirect}~Direct EEF\par
\setlength{\tabcolsep}{1.5pt}
\renewcommand{\arraystretch}{1.07}
\begin{tabular*}{\columnwidth}{@{\extracolsep{\fill}}llr@{}}
\toprule
\textbf{Task} & \textbf{Share of steps} & \textbf{Success}\\
\midrule
Fold clothes & \mixbar{100.8069}{0.8770}{2.3161} & 13/15\\
Stack blocks & \mixbar{96.9636}{0.9329}{6.1035} & 15/15\\
Stack bowls & \mixbar{95.4187}{0.0000}{8.5813} & 15/15\\
Pour liquid & \mixbar{91.5801}{0.7011}{11.7188} & 15/15\\
Arrange digits & \mixbar{87.7991}{0.1418}{16.0591} & 15/15\\
Sort nesting dolls & \mixbar{86.7274}{0.2684}{17.0042} & 15/15\\
Sweep blocks & \mixbar{78.3988}{4.6556}{20.9456} & 11/15\\
Pack objects & \mixbar{76.5774}{3.1437}{24.2788} & 14/15\\
Laptop and headphones & \mixbar{75.6183}{1.7973}{26.5844} & 12/15\\
Make toast & \mixbar{64.0839}{4.1776}{35.7385} & 15/15\\
Hang mugs & \mixbar{62.9205}{1.0736}{40.0058} & 15/15\\
Push T & \mixbar{60.4490}{0.3878}{43.1633} & 14/15\\
\bottomrule
\end{tabular*}
\caption{\textbf{Control allocation on all 12 Generalization tasks.} Bars show the share of executed steps in each mode for PRIORA-RGB. Counts give successful episodes out of 15.}
\label{fig:control_mix}
\end{figure}

Of the 302,295 control steps, 79.73\% follow unmodified WALL prefixes, 1.82\% follow edited prefixes, and 18.45\% use direct EEF control, including active observation. The controller uses both unmodified WALL prefixes and direct EEF control in 332 of 437 successful episodes. Figure~\ref{fig:control_mix} shows the breakdown for the 12 Generalization tasks.

These results provide preliminary evidence that WALL's learned action priors and GPT's reasoning complement each other during execution. WALL supplies most of the motion. GPT can help the robot correct deviations by using execution feedback to revise instructions, adjust trajectories, or control the end effectors directly (Appendix~\ref{app:trace_eval}).

\subsection{Token Usage, Cost, and Runtime}
\label{sec:usage}

\begin{table}[!t]
\caption{\textbf{Mean GPT usage, estimated cost, and adjusted control time per episode.}}
\label{tab:usage}
\centering\small
\setlength{\tabcolsep}{2pt}
\renewcommand{\arraystretch}{1.07}
\begin{tabular*}{\columnwidth}{@{\extracolsep{\fill}}lrr@{}}
\toprule
Metric & PRIORA-Full & PRIORA-RGB\\
\midrule
GPT calls & 84.85 & 72.39\\
Total GPT tokens & 7,902,590 & 6,561,725\\
Estimated GPT cost & \$4.74 & \$4.00\\
Control time (min) & 23.86 & 22.79\\
\bottomrule
\end{tabular*}
\end{table}

We measured GPT usage and control time over 170 episodes per configuration on the same 34 non-Open tasks, with different layouts (Table~\ref{tab:usage}). At the standard short-context rates for GPT-6.3 Astra \citep{openaiAstraPricing}, we estimate a mean GPT cost of \$4.74 per episode for PRIORA-Full and \$4.00 for PRIORA-RGB. We exclude excess network delays and pauses for quota checks from control time (Appendix~\ref{app:usage}).

\section{Limitations}
\label{sec:limitations}

PRIORA calls GPT at least once before executing each action chunk, even when it accepts the proposed motion unchanged. Tool queries and trajectory previews can require further calls, increasing both latency and inference cost (Table~\ref{tab:usage}). In RoboDojo, the simulator can pause while GPT reasons. In a dynamic real-world scene, an object can move between observation and execution, invalidating a trajectory before the robot starts to move. The controller monitors grasps and handoffs at 25\,Hz during execution, but these checks cannot compensate for changes in the scene while the agent deliberates.

\section{Conclusion}
\label{sec:conclusion}

PRIORA integrates learned action priors into the reasoning loop of a robot-use-agent. By inspecting a proposed trajectory in the current scene, the agent can decide which parts to execute, where to intervene, and how to guide the next proposal. On RoboDojo, PRIORA-Full averages 85.28\% success across five dimensions. Both configurations perform particularly well on Generalization, with success rates of 96.67\% for Full and 93.89\% for RGB. In the RGB evaluation, the robot follows unmodified WALL trajectories for 79.73\% of control steps, yet 332 of 437 successful episodes combine these trajectories with direct end-effector control by GPT. These results provide preliminary evidence that PRIORA effectively integrates multimodal reasoning and learned action priors for generalist robot manipulation.

\begingroup\small\raggedright

\endgroup
\clearpage
\appendix
\onecolumn
\section{Additional Related Work}
\label{app:related_coordination}

\paragraph{Coordination during skill execution.}
A planning agent can use the time during which one skill runs to prepare the next \citep{rart,asyncrobot}. It can also monitor visual constraints to anticipate failure \citep{codeasmonitor} or use a recovery program before handing control back to a learned policy \citep{gr00t2}. These decisions concern when to continue or interrupt a skill. Reviewing a proposed trajectory lets the agent intervene before the robot executes the motion in question.

\paragraph{Trajectories as visual inputs.}
RT-Trajectory and HAMSTER use a desired path to guide a policy \citep{rttrajectory,hamster}. TraceVLA overlays past motion on the current observation \citep{tracevla}. In PRIORA, the projected path depicts the motion that the action model proposes. The reasoning agent can thus compare the proposed fingertip motion with the intended interaction before execution. Whether the gripper actually establishes contact must still be assessed from execution feedback.

\section{Implementation Details}
\label{app:implementation}

\subsection{Decision and Execution Loop}
\label{app:loop}

\begin{algorithm}[H]
\caption{PRIORA's decision and execution loop}
\label{alg:priora}
\small
\renewcommand{\algorithmicrequire}{\textbf{Input}}
\renewcommand{\algorithmicensure}{\textbf{Initialize}}
\begin{algorithmic}[1]
\REQUIRE Task $L$, reasoning model $\pi_{\mathrm G}$, action model $\pi_{\mathrm A}$, and control budget $T_{\max}$.
\ENSURE Observe the scene and robot state. Initialize episode memory and set $k=t_0=0$ and $\ell_0^{(0)}=L$.
\STATE \textbf{while} the episode is active and $t_k<T_{\max}$ \textbf{do}
\STATE \quad \textbf{if} a grasp alarm or a blocked handoff interrupted the previous motion \textbf{then}
\STATE \qquad Generate a WRITE correction from the observation at interruption and go to line 13.
\STATE \quad \textbf{(a)} Save memory $m_k$ before the first query and generate a proposal using Equation~\eqref{eq:proposal}.
\STATE \quad \textbf{(b)} Project the fingertips, select views, compute relative motion, and index 3D surface points.
\STATE \quad \textbf{(c)} Review the inputs in Table~\ref{tab:inputs} and call tools and skills as needed to resolve uncertainty.
\STATE \qquad \textbf{if} a new view is needed \textbf{then} save the observing arm's state and image before its first move.
\STATE \qquad\quad Move the arm, inspect and adjust the view, update history, then accept or release the view and go to line 1.
\STATE \qquad Assess the previous motion from incremental RGB-D history and feedback. Infer the intent of the proposal.
\STATE \qquad \textbf{if} the decision is SPLIT or REPLAN \textbf{then} update the subtask instruction.
\STATE \qquad\quad Regenerate the proposal from the same observation and $m_k$, then go to line 5.
\STATE \qquad Select PASS, EDIT, or WRITE. If the controller rejects the intervention, go to line 6.
\STATE \quad For WRITE, time the waypoints and check feasibility. Revise and retry if the check fails.
\STATE \quad For fine PASS, EDIT, or WRITE, freeze the selected trajectory and review its projection.
\STATE \qquad If revision is needed, go to line 3 for recovery or line 6 for ordinary review.
\STATE \quad Execute the motion with the requested grasp and handoff checks. Interrupt on an alarm or blocked release.
\STATE \quad Update time, observations, and history using the steps actually executed. Advance $k$ and return to line 1.
\end{algorithmic}
\end{algorithm}

Reading stored observations, revising instructions, and inspecting previews leave the physical step unchanged. Once the agent accepts a view, line 4 uses the observing arm's state and wrist image from before its first move. The controller takes only the working arm's motion from the new proposal and holds the observing arm at its acquired pose and gripper opening.

\subsection{Skills and Tool Interfaces}
\label{app:tools}

The agent has access to two skills and nine tools. The \texttt{robodojo-hybrid-rollout} skill describes how to review a proposal and submit a decision. The \texttt{observe-spatial-relation} skill guides feature selection, camera placement, and view confirmation.

\paragraph{Episode and proposal management.}
\texttt{robodojo\_start} starts an episode and returns the first proposal. The legacy interface \texttt{pi05\_infer} requests a proposal from WALL. The controller keeps a separate workspace and model memory for each episode. Repeated queries at the same physical step reuse the keyframe memory and random state from before the first query. When the agent takes control for more than $H$ steps, the controller supplies WALL with intermediate observations in batches covering at most $H$ steps each.

\paragraph{Observation and memory.}
\texttt{spatial\_query} retrieves surface coordinates and original images from current or past frames. The agent uses \texttt{spatial\_remember} and \texttt{spatial\_recall} to store and retrieve local image patches with their 3D coordinates and timestamps. With \texttt{wall\_camera\_view}, it selects a viewpoint, moves the free arm, and accepts or releases the view.

\paragraph{Instruction and motion control.}
\texttt{wall\_set\_subtask} replaces the instruction and pending proposal at the current step. The agent submits a motion with \texttt{robodojo\_execute}, which returns a preview or the execution result. The agent uses \texttt{wall\_review\_projection} to approve the preview for execution or return the motion for revision.

\subsection{Spatial Grounding and Active Observation}
\label{app:spatial}

At pixel $(u,v)$ with optical depth $Z\in[0.1,10]\,\mathrm{m}$, the controller uses the intrinsics and measured camera pose at the time of capture to compute the homogeneous coordinates of the visible surface in the environment frame,
\begin{equation}
 \bar p^E=T_{EC}\begin{bmatrix}ZK_C^{-1}[u,v,1]^\top\\1\end{bmatrix}.
 \label{eq:backproject}
\end{equation}
The initial projection covers up to 32 steps within the remaining budget. For wrist view selection, an opening below $0.5$ indicates a closed gripper. We compare all pairs of wrist poses, including the measured start. We treat a wrist as stationary if no pair differs by more than $5$\,mm in translation or $3^\circ$ in rotation.

Even if the agent adjusts the view several times, WALL receives the observing arm's state and wrist image from before the first adjustment. The live overlay from that wrist shows only the working arm's fingertip paths. PRIORA can reproject both wrist images into the current head view to fill occluded regions. WALL and the agent retain the original head images in their histories. Once the agent accepts the view, the controller holds the observing arm at its measured pose and opening, including during EDIT and WRITE. Releasing the view restores live inputs from both arms to WALL.

\subsection{Trajectory Review and Control Parameters}
\label{app:control}

For fine alignment, the agent specifies a moving feature, a target box, and a camera view. The feature can be one fingertip, the midpoint between the fingertips, or a visible point on a held object. The controller checks that the projection at the designated step falls inside the box and that the review uses the annotated view. For a motion that requires review without a target box, the endpoint must be visible in the selected view. Changing the trajectory invalidates the preview.

The controller (revision \texttt{48830a2}) solves inverse kinematics from 32 seeds and selects a valid solution close to the current joint configuration. Joint motion is limited to $0.20$\,rad per step. The controller checks for self-collision and table collision at nine equally spaced points along each joint path, including the endpoints. It also checks the elbow range of motion. PASS adds no smoothing. For EDIT and WRITE, smoothing starts from the last acknowledged command. The gripper latches closed when WALL's opening command falls to $0.65$ or below and unlatches at $0.90$ or above. Only executed steps update the latch.

\subsection{Grasp and Handoff Supervision}
\label{app:grasp}

The grasp monitor retains up to six recent valid readings. At each step it takes the smaller of the two fingertip normal force magnitudes. Excluding the last two readings, it uses the second largest of at least two earlier readings as the reference force $F$. An alarm fires if $F\geq1\,\mathrm{N}$ and both recent readings fall below $F$ by at least $\max(1\,\mathrm{N},0.15F)$. The monitor estimates finger spacing from the sum of the two finger joint displacements. When three consecutive readings span at most $0.5$\,mm, their median defines the reference spacing. After a gap of zero or one step, two consecutive readings at least $2$\,mm below this reference also trigger an alarm.

Before a handoff, each finger of the receiving gripper must sustain at least $1$\,N over three consecutive steps. Over that window, the force range for each finger must stay within $15\%$ of its own peak, and the spacing range must stay within $0.5$\,mm. The controller blocks release by the donor if any measurement is missing or any condition fails.

\clearpage
\section{Evaluation Details}
\label{app:eval}
\subsection{Results by Task}
\label{app:taskcounts}

\begin{table}[H]
\caption{\textbf{Task coverage and control allocation.} Each task has 15 episodes per configuration. Bold rows give totals by dimension. Step totals cover the 510 RGB episodes at evaluation seed~2. Percentages partition all RGB steps for each task. Direct EEF includes active observation. Dashes mark tasks outside the RGB evaluation.}
\label{tab:bytask}
\centering\small
\setlength{\tabcolsep}{3.5pt}
\renewcommand{\arraystretch}{1.02}
\begin{tabular*}{\linewidth}{@{\extracolsep{\fill}}lrrrrrr@{}}
\toprule
 & \multicolumn{2}{c}{\textbf{Successes}} & \multicolumn{4}{c}{\textbf{PRIORA-RGB execution}}\\
\cmidrule(lr){2-3}\cmidrule(l){4-7}
\textbf{RoboDojo task} & Full & RGB & Steps & WALL (\%) & Edit (\%) & Direct EEF (\%)\\
\midrule
\textbf{Generalization} & \textbf{174/180} & \textbf{169/180} & & & &\\
\texttt{stack\_bowls} & 15/15 & 15/15 & 4,363 & 91.75 & 0.00 & 8.25\\
\texttt{push\_T} & 15/15 & 14/15 & 5,096 & 58.12 & 0.37 & 41.50\\
\texttt{pack\_objects\_into\_box} & 13/15 & 14/15 & 12,538 & 73.63 & 3.02 & 23.35\\
\texttt{fold\_clothes} & 14/15 & 13/15 & 4,625 & 96.93 & 0.84 & 2.23\\
\texttt{hang\_mugs} & 15/15 & 15/15 & 9,590 & 60.50 & 1.03 & 38.47\\
\texttt{sweep\_blocks} & 15/15 & 11/15 & 11,996 & 75.38 & 4.48 & 20.14\\
\texttt{pour\_liquid\_into\_cup} & 14/15 & 15/15 & 3,115 & 88.06 & 0.67 & 11.27\\
\texttt{make\_toast} & 15/15 & 15/15 & 11,352 & 61.62 & 4.02 & 34.36\\
\texttt{arrange\_largest\_number} & 15/15 & 15/15 & 8,801 & 84.42 & 0.14 & 15.44\\
\texttt{sort\_nesting\_dolls\_by\_size} & 14/15 & 15/15 & 10,850 & 83.39 & 0.26 & 16.35\\
\texttt{store\_laptop\_and\_headphones} & 14/15 & 12/15 & 9,432 & 72.71 & 1.73 & 25.56\\
\texttt{stack\_blocks} & 15/15 & 15/15 & 3,902 & 93.23 & 0.90 & 5.87\\
\addlinespace[2pt]
\textbf{Precision} & \textbf{97/120} & \textbf{87/120} & & & &\\
\texttt{fasten\_screws} & 7/15 & 8/15 & 25,634 & 88.70 & 0.98 & 10.32\\
\texttt{plug\_in\_charger} & 14/15 & 14/15 & 4,838 & 71.83 & 1.18 & 26.99\\
\texttt{insert\_tubes} & 13/15 & 11/15 & 6,848 & 71.57 & 1.65 & 26.78\\
\texttt{pour\_balls\_into\_vase} & 14/15 & 14/15 & 6,129 & 80.89 & 4.06 & 15.04\\
\texttt{play\_Xylophone} & 7/15 & 1/15 & 7,498 & 30.13 & 2.36 & 67.51\\
\texttt{deposit\_coin} & 14/15 & 14/15 & 2,950 & 88.61 & 1.05 & 10.34\\
\texttt{insert\_key} & 13/15 & 10/15 & 4,109 & 52.15 & 8.42 & 39.43\\
\texttt{build\_tower} & 15/15 & 15/15 & 10,841 & 95.38 & 0.29 & 4.34\\
\addlinespace[2pt]
\textbf{Long-Horizon} & \textbf{101/120} & \textbf{93/120} & & & &\\
\texttt{fill\_pen\_holder} & 15/15 & 14/15 & 12,064 & 78.33 & 2.20 & 19.47\\
\texttt{classify\_objects} & 15/15 & 15/15 & 11,449 & 82.60 & 1.60 & 15.80\\
\texttt{put\_bottles\_into\_dustbin} & 15/15 & 15/15 & 6,747 & 88.69 & 0.00 & 11.31\\
\texttt{play\_tic\_tac\_toe} & 11/15 & 13/15 & 14,026 & 83.40 & 0.12 & 16.48\\
\texttt{fill\_egg\_holder} & 4/15 & 0/15 & 10,500 & 78.70 & 3.39 & 17.90\\
\texttt{organize\_table} & 13/15 & 12/15 & 11,103 & 75.75 & 1.89 & 22.36\\
\texttt{make\_kong} & 14/15 & 12/15 & 6,661 & 85.81 & 0.30 & 13.89\\
\texttt{play\_stacking\_toy} & 14/15 & 12/15 & 15,580 & 62.46 & 6.13 & 31.41\\
\addlinespace[2pt]
\textbf{Memory} & \textbf{86/90} & \textbf{88/90} & & & &\\
\texttt{cover\_blocks} & 15/15 & 15/15 & 7,841 & 98.01 & 0.00 & 1.99\\
\texttt{match\_and\_pick\_from\_conveyor} & 13/15 & 15/15 & 6,626 & 95.71 & 0.69 & 3.59\\
\texttt{swap\_blocks} & 14/15 & 15/15 & 6,669 & 98.64 & 0.00 & 1.36\\
\texttt{swap\_T} & 14/15 & 14/15 & 4,529 & 77.70 & 5.78 & 16.52\\
\texttt{press\_by\_number} & 15/15 & 14/15 & 5,235 & 90.12 & 2.16 & 7.72\\
\texttt{imitate\_sorting\_sequence} & 15/15 & 15/15 & 18,758 & 94.96 & 0.17 & 4.87\\
\addlinespace[2pt]
\textbf{Open} & \textbf{83/120} & --- & & & &\\
\texttt{align\_blocks} & 15/15 & --- & --- & --- & --- & ---\\
\texttt{general\_pickup} & 15/15 & --- & --- & --- & --- & ---\\
\texttt{solve\_equation} & 15/15 & --- & --- & --- & --- & ---\\
\texttt{stack\_blocks\_by\_language} & 15/15 & --- & --- & --- & --- & ---\\
\texttt{classify\_objects\_by\_language} & 11/15 & --- & --- & --- & --- & ---\\
\texttt{pick\_from\_conveyor\_by\_image} & 9/15 & --- & --- & --- & --- & ---\\
\texttt{store\_tools\_in\_toolbox} & 2/15 & --- & --- & --- & --- & ---\\
\texttt{pour\_by\_language} & 1/15 & --- & --- & --- & --- & ---\\
\bottomrule
\end{tabular*}
\end{table}

\clearpage
\subsection{RGB Evaluation and Additional Episodes}
\label{app:rgb_protocol}

We ran PRIORA-RGB on RoboDojo revision \texttt{a2bf7a7} with evaluation seed~2. Each layout retains its own reset seed. The controller receives RGB images and robot state without simulator depth or contact forces. For a point or region query, FT7 predicts metric depth for the head and both wrist views at the requested step. The controller backprojects only the requested pixels and caches depth maps for up to eight steps per episode. Viewing RGB frames and projecting fingertip trajectories require no depth inference.

The Roboscience team fine-tuned the multi-view Giant branch of Depth Anything 3 \citep{lin2025depthanything3} on RoboDojo RGB-D frames covering 54 task variants. The FT7 model card \citep{roboscience2026ft7} lists exploration frames from all seed~0 layouts and seed~1 layouts 0--7. It also lists task executions recorded during development and selected hard cases without specifying their seeds. We used the released checkpoint without further training. These local results do not establish Agent Track eligibility.

We pool standard and randomized episodes within each task. Giving the two layout types equal weight within each Generalization task changes the Generalization rate from 93.89\% to 93.75\% and the non-Open mean from 85.42\% to 85.38\%. Table~\ref{tab:rgb_interim} also reports RoboDojo's partial-credit score on a 0--100 scale. Pooling successes over episodes gives 85.69\% for the main evaluation and 85.07\% for all completed episodes.

\begin{table}[H]
\caption{\textbf{PRIORA-RGB at evaluation seed 2.} The 603 completed episodes include the 510 in the main evaluation and 93 additional episodes across 33 tasks, giving 15 to 20 episodes per task. Rates and scores weight tasks equally within dimensions. The final row gives pooled counts and equally weighted means across dimensions.}
\label{tab:rgb_interim}
\centering\small
\renewcommand{\arraystretch}{1.13}
\begin{tabular*}{\linewidth}{@{\extracolsep{\fill}}lrrrrrr@{}}
\toprule
&\multicolumn{3}{c}{\textbf{Main evaluation (15 per task)}} & \multicolumn{3}{c}{\textbf{All completed episodes}}\\
\cmidrule(lr){2-4}\cmidrule(l){5-7}
Dimension & Successes & SR (\%) & Score & Successes & SR (\%) & Score\\
\midrule
Generalization & 169/180 & 93.89 & 94.36 & 198/214 & 92.64 & 93.04\\
Precision & 87/120 & 72.50 & 76.63 & 107/144 & 73.05 & 77.04\\
Long-Horizon & 93/120 & 77.50 & 83.58 & 103/137 & 76.18 & 82.44\\
Memory & 88/90 & 97.78 & 97.78 & 105/108 & 97.37 & 97.37\\
\midrule
\textbf{Non-Open} & 437/510 & \textbf{85.42} & 88.09 & 513/603 & \textbf{84.81} & 87.47\\
\bottomrule
\end{tabular*}
\end{table}

As of December 14, 2026, we had completed 603 episodes. We count one designated attempt per episode. We use a later attempt for 11 of the 510 episodes in Table~\ref{tab:main}. Nine of these attempts succeeded. Excluding all 11 gives a non-Open mean of 85.54\% on the remaining 499 episodes. We replaced one invalid imitation layout within the same task. In block covering and tic-tac-toe, we count identical layout files with distinct identifiers and reset seeds as separate episodes. Independent xylophone retests are excluded.

\subsection{Full Development Rollouts and Instruction Changes}
\label{app:trace_eval}

The separate archive of 210 Full development rollouts contains 6,044 executed segments and 125,608 control steps. It predates the present controller settings. Some runs involved simulator or scoring issues, including a revised mug evaluator, a revised xylophone velocity threshold, and a separate coin replay. We use the recorded motion sequences only. They contribute no additional outcomes to Table~\ref{tab:main}.

We count a return when one or more consecutive edited or direct segments lie between unmodified WALL prefixes. We observe 995 returns across the 210 rollouts. The controller returns to WALL at least once in 183 rollouts and at least twice in 157. We compare active instructions on adjacent executed segments, which omits proposals discarded before execution. The instruction changes 184 times across 64 rollouts. In 121 cases spanning 50 rollouts, the first segment under the new instruction follows an unmodified WALL prefix. In one packing rollout, the agent asks the left arm to center the box while the right arm holds a toothbrush. It commands 20 direct steps followed by 90 unmodified WALL steps under that instruction. The next instruction specifies the toothbrush orientation, and WALL supplies the next 17 steps unchanged.

\clearpage
\subsection{Sources and Evaluation Protocols for Table~\ref{tab:main}}
\label{app:sources}

We use the success rates on the December 14, 2026 RoboDojo leaderboard \citep{robodojo2026dec}. The Sim panel reports five dimensions. For the Agent and Agent$^\ast$ panels we retain only the four dimensions used by the Agent Track. We do not fill in Open results from other runs. Architecture describes the evaluated controller. Agent alone denotes a system without a VLA or WAM. A dash indicates an unavailable result, an unassessed rule difference, or an inapplicable field.

RGB outperforms HexaShell on seven Generalization tasks, ties on three, and trails on two. Each task contributes one twelfth of its success-rate difference to the mean gap. Laptop and headphone storage and object packing account for 11.11 of the 13.89 percentage points. Weighting standard and randomized layouts equally for both systems gives 10.95 out of 13.75 points. Standalone WALL achieves 22.00\% and 8.67\% on these two tasks \citep{robodojo2026dec}. In the successful RGB episodes, unmodified WALL trajectories account for 5,332 of 7,032 steps on storage and 8,463 of 11,238 on packing. Direct control includes active observation. Differences in layouts, sensing, and reasoning models preclude isolating the effect of the VLA from these comparisons.

The RSI column records recursive self-improvement, including automated revisions to programs or reusable experience based on earlier episodes during development. A frozen controller at evaluation time can therefore have an RSI check. We leave this column blank when the authors do not report such a procedure. The $\ast$ column separately records differences from the revised rules \citep{robodojoAgentRules}. For instance, the leaderboard flags HexaShell for iterative tuning, but its description does not establish automated self-improvement. For systems outside the leaderboard, we add a dagger to checks based on the published protocol or our implementation. Full uses simulator depth and fingertip forces. RGB removes these inputs. A blank does not establish eligibility. For \href{https://arxiv.org/abs/2612.11024}{WorldScape-R$^{2}$SI}, \href{https://github.com/XPolicyLab/XPolicyLab/pull/278}{Mibot-RUA}, \href{https://github.com/XPolicyLab/XPolicyLab/pull/214}{GO-3 Nano Preview}, \href{https://github.com/XPolicyLab/XPolicyLab/pull/175}{SenseNova-RoboRSI}, and \href{https://yanming03.github.io/PhysicalRSI/v2/}{PhysicalRSI}, we base the RSI labels on the teams' accounts of how they developed their controllers.

PyRUA-Lean runs an agent online \citep{pyrua_lean}. Its developers also released PyRUA-RSI, which runs one fixed Python program per task without calling a language model at evaluation time \citep{pyruarsi}. Its five dimension rates come from 2,100 episodes on seed~0, also used to develop the programs. The team reports a five-dimension mean of 80.73\% on the held-out seed~2. We keep that result separate from the seed~0 breakdown. PyRUA-REAL is a distinct leaderboard entry \citep{pyrua_real,robodojo2026dec}.

For independent reports we average dimension rates before rounding. The four-dimension mean excludes Open. This choice can change the aggregate, especially when a study evaluates more layouts in one dimension than in another.

\textbf{X-Harness.} We sum the solved episodes in Table~22 of \citet{xharness} for WALL-OSS 1.0 Lite. In the dimension order of Table~\ref{tab:main}, the denominators are 240, 160, 160, 120, and 160. The offline programs solve 152, 90, 70, 84, and 83 episodes. In the semi-online setting (rescue), with up to 24 turns of online recovery, the counts rise to 167, 97, 74, 88, and 98. The resulting five-dimension means round to the reported 57.0\% and 62.2\%. Both variants use programs refined on task rollouts. The model pool includes Claude Opus 5.5, GPT-6 Astra, and Gemini 4 Argon.

\textbf{InteractVLA.} We use the MR-0 results in Tables~2 and~4 of \citet{interactvla}. The online and RSI variants report overall success rates of 26.0\% and 48.62\%. Equal weighting of the published dimension rates gives 21.72\% and 48.75\%, respectively. We could not reproduce the reported aggregates from those rates. The RSI variant reuses experience across episodes.

\textbf{PreFlight.} Table~2 of \citet{preflight} reports 232/460 (50.43\%) without Open and 283/540 (52.41\%) overall for $\pi_{0.5}$. The dimension counts are 115/240, 38/80, 42/80, 37/60, and 51/80. Pooling episodes gives Generalization 240 of the 540 trials. Giving each dimension equal weight yields 52.40\% and 54.67\%.

\begin{table}[!ht]
\caption{\textbf{Agent and VLA results on selected RoboDojo tasks.} Each study chooses its own tasks. We retain the authors' success rates and exclude these subsets from the dimension averages in Table~\ref{tab:main}.}
\label{tab:subsets}
\centering\small
\setlength{\tabcolsep}{3pt}
\renewcommand{\arraystretch}{1.1}
\begin{tabular*}{\linewidth}{@{\extracolsep{\fill}}lllrr@{}}
\toprule
System & Agent model & Action policy & Tasks & Success (\%)\\
\midrule
GPT-as-Policy (hybrid) \citep{gptaspolicy} & GPT-6 Astra & $\pi_{0.5}$ & 10 & 48.00\\
ESI \citep{supp_esi2026} & GPT-6 Astra & Adapted $\pi_{0.5}$ & 10 & 49.41\\
Next-Manip \citep{nextmanip} & GPT-6 Astra & Simate & 12 & 59.58\\
\bottomrule
\end{tabular*}
\end{table}

\clearpage
\subsection{Token Accounting and Cost Estimates}
\label{app:usage}

For each configuration, we analyze five episodes per non-Open task. The two configurations use different layouts, so the differences in Table~\ref{tab:usage} cannot be attributed to the observation inputs alone. For each episode, we count only the retained attempt. We remove duplicate usage reports and exclude retries with no metered inference. We include metered calls made after recovery.

\begin{table}[H]
\caption{\textbf{Mean GPT token counts and estimated costs per episode.} Rates are in US dollars per million tokens. Indented rows partition the input and output totals. We calculate costs before rounding.}
\label{tab:token_detail}
\centering\small
\setlength{\tabcolsep}{3pt}
\renewcommand{\arraystretch}{1.13}
\begin{tabular*}{\linewidth}{@{\extracolsep{\fill}}lrrrrr@{}}
\toprule
& & \multicolumn{2}{c}{\textbf{PRIORA-Full}} & \multicolumn{2}{c}{\textbf{PRIORA-RGB}}\\
\cmidrule(lr){3-4}\cmidrule(l){5-6}
Token category & Rate & Tokens & Cost (\$) & Tokens & Cost (\$)\\
\midrule
Input & --- & 7,889,823 & 4.23 & 6,550,981 & 3.57\\
\quad Cached & 0.40 & 7,748,732 & 3.10 & 6,426,385 & 2.57\\
\quad Uncached & 8.00 & 141,091 & 1.13 & 124,596 & 1.00\\
Output & 40.00 & 12,767 & 0.51 & 10,744 & 0.43\\
\quad Reasoning & 40.00 & 2,331 & 0.09 & 1,986 & 0.08\\
\quad Other & 40.00 & 10,436 & 0.42 & 8,758 & 0.35\\
\midrule
\textbf{Total} & --- & \textbf{7,902,590} & \textbf{4.74} & \textbf{6,561,725} & \textbf{4.00}\\
\bottomrule
\end{tabular*}
\end{table}

Cached tokens account for 98.21\% of input tokens for Full and 98.10\% for RGB. We apply the standard short-context prices for GPT-6.3 Astra \citep{openaiAstraPricing} separately to uncached input, cached input, and output. Let $U$, $C$, and $O$ denote the corresponding counts per episode. The estimated cost in US dollars is
\[
  \widehat{c}_{\mathrm{GPT}} = (8U + 0.40C + 40O)/10^6.
\]
We count reasoning tokens once as part of the output. These are API-equivalent estimates. The aggregate logs do not identify cache writes or individual requests above 272,000 input tokens. We therefore omit separate cache-write charges and long-context surcharges. The estimates cover GPT inference only and exclude local compute, including WALL inference.

We measure elapsed time during robot control. We subtract pauses for quota checks and any estimated network delay in excess of the usual latency on our local connection. Full uses this connection throughout, so we make no network adjustment for Full. Both means retain normal network latency.


\begin{thebibliography}{37}
\providecommand{\natexlab}[1]{#1}
\providecommand{\url}[1]{\texttt{#1}}
\expandafter\ifx\csname urlstyle\endcsname\relax
  \providecommand{\doi}[1]{doi: #1}\else
  \providecommand{\doi}{doi: \begingroup \urlstyle{rm}\Url}\fi

\bibitem[Black et~al.(2025)Black, Brown, Darpinian, Dhabalia, Driess, Esmail, Equi, Finn, Fusai, Galliker, Ghosh, Groom, Hausman, Ichter, Jakubczak, Jones, Ke, LeBlanc, Levine, Li-Bell, Mothukuri, Nair, Pertsch, Ren, Shi, Smith, Springenberg, Stachowicz, Tanner, Vuong, Walke, Walling, Wang, Yu, and Zhilinsky]{pi05}
Black, K., Brown, N., Darpinian, J., Dhabalia, K., Driess, D., Esmail, A., Equi, M.~R., Finn, C., Fusai, N., Galliker, M.~Y., Ghosh, D., Groom, L., Hausman, K., Ichter, B., Jakubczak, S., Jones, T., Ke, L., LeBlanc, D., Levine, S., Li-Bell, A., Mothukuri, M., Nair, S., Pertsch, K., Ren, A.~Z., Shi, L.~X., Smith, L., Springenberg, J.~T., Stachowicz, K., Tanner, J., Vuong, Q., Walke, H., Walling, A., Wang, H., Yu, L., and Zhilinsky, U.
\newblock {$\pi_{0.5}$}: A vision-language-action model with open-world generalization.
\newblock In \emph{Conference on Robot Learning}, volume 305 of \emph{Proceedings of Machine Learning Research}, pp.\  17--40. PMLR, 2025.
\newblock URL \url{https://proceedings.mlr.press/v305/black25a.html}.

\bibitem[Cai et~al.(2026)Cai, Wang, Han, Cheng, Liu, and Wang]{supp_esi2026}
Cai, Y., Wang, Z., Han, C., Cheng, Y., Liu, H., and Wang, Z.
\newblock {ESI: An Embodied Self-Improvement Flywheel for LLM-VLA Agents}.
\newblock \emph{arXiv preprint arXiv:2611.18176}, 2026.
\newblock URL \url{https://arxiv.org/abs/2611.18176}.

\bibitem[Chen et~al.(2026)Chen, Chen, Li, Tang, Su, Lu, Wan, Chen, Liu, Yan, Su, Dou, Wang, Zhang, Liu, Qin, Liang, Wu, Lin, Lin, Wang, He, Wu, Wu, Zhou, Lei, Yu, Ji, Jin, Lin, Li, Xiong, Xu, Li, Chai, Xie, Wang, Mu, Dong, Matusik, Ding, Ding, Luo, and Tomizuka]{robodojo}
Chen, T., Chen, Y., Li, Z., Tang, J., Su, K., Lu, H., Wan, W., Chen, B., Liu, S., Yan, H., Su, H., Dou, Z., Wang, K., Zhang, D., Liu, Y., Qin, Y., Liang, Q., Wu, Q., Lin, Z., Lin, W., Wang, Y., He, M., Wu, T., Wu, R., Zhou, J., Lei, K.-C., Yu, H., Ji, Y., Jin, W., Lin, G., Li, X., Xiong, Q., Xu, R., Li, Z., Chai, W., Xie, E., Wang, Z., Mu, Y., Dong, H., Matusik, W., Ding, M., Ding, W., Luo, P., and Tomizuka, M.
\newblock {RoboDojo}: A unified sim-and-real benchmark for comprehensive evaluation of generalist robot manipulation policies.
\newblock \emph{arXiv preprint arXiv:2607.04434}, 2026.
\newblock URL \url{https://arxiv.org/abs/2607.04434}.

\bibitem[Chu et~al.(2026)Chu, Barr, Le~Goues, O'Hearn, Harman, Sarro, and Ye]{openrua}
Chu, Z., Barr, E.~T., Le~Goues, C., O'Hearn, P., Harman, M., Sarro, F., and Ye, H.
\newblock {OpenRUA}: Robot-use agents are zero-shot visuomotor policies.
\newblock \emph{arXiv preprint arXiv:2610.02459}, 2026.
\newblock URL \url{https://arxiv.org/abs/2610.02459}.

\bibitem[Dey et~al.(2026)Dey, Van~Gool, and Paudel]{asyncrobot}
Dey, S., Van~Gool, L., and Paudel, D.~P.
\newblock Asynchronous reasoning and control for efficient robot manipulation.
\newblock \emph{arXiv preprint arXiv:2611.05155}, 2026.
\newblock URL \url{https://arxiv.org/abs/2611.05155}.

\bibitem[Gao et~al.(2026)Gao, Zeng, Zhou, Ge, Shangguan, Wang, Wan, Zheng, Zhu, Li, Wu, Wang, He, Jia, Wu, and He]{hexashell}
Gao, H., Zeng, J., Zhou, A., Ge, S., Shangguan, X., Wang, Y., Wan, Y., Zheng, Z., Zhu, J., Li, X., Wu, D., Wang, Y., He, L., Jia, Z., Wu, S., and He, X.
\newblock {HexaShell}: A universal harness for robot coding agents in simulation and the real world.
\newblock Technical report, 2026.
\newblock URL \url{https://hexafuture.ai/blog/hexashell-universal/assets/HexaShell-Universal-20261104.pdf}.
\newblock November 4, 2026 version.

\bibitem[Gu et~al.(2023)Gu, Kirmani, Wohlhart, Lu, Gonzalez~Arenas, Rao, Yu, Fu, Gopalakrishnan, Xu, Sundaresan, Xu, Su, Hausman, Finn, Vuong, and Xiao]{rttrajectory}
Gu, J., Kirmani, S., Wohlhart, P., Lu, Y., Gonzalez~Arenas, M., Rao, K., Yu, W., Fu, C., Gopalakrishnan, K., Xu, Z., Sundaresan, P., Xu, P., Su, H., Hausman, K., Finn, C., Vuong, Q., and Xiao, T.
\newblock {RT-Trajectory}: Robotic task generalization via hindsight trajectory sketches.
\newblock \emph{arXiv preprint arXiv:2311.01977}, 2023.
\newblock URL \url{https://arxiv.org/abs/2311.01977}.

\bibitem[Hou \& Zhao(2026)Hou and Zhao]{langgap}
Hou, Y. and Zhao, L.
\newblock {LangGap}: Diagnosing and closing the language gap in vision-language-action models.
\newblock \emph{arXiv preprint arXiv:2603.00592}, 2026.
\newblock URL \url{https://arxiv.org/abs/2603.00592}.

\bibitem[Jiang et~al.(2026)Jiang, Cao, He, Deng, Wu, Sun, Wang, Zhang, Zheng, Song, Luo, and Luo]{jiang2026groundinggap}
Jiang, S., Cao, J., He, Q., Deng, F., Wu, K., Sun, J., Wang, J., Zhang, Q., Zheng, Q., Song, C., Luo, P., and Luo, A.~F.
\newblock Encoded but not in control: Revealing the grounding gap in vision-language robot policies.
\newblock \emph{arXiv preprint arXiv:2610.06235}, 2026.
\newblock URL \url{https://arxiv.org/abs/2610.06235}.

\bibitem[Lai et~al.(2026)Lai, Zhong, Li, Wang, Liu, Tang, Li, Xiao, Yang, Zhao, Mai, and Fan]{xharness}
Lai, Y., Zhong, J., Li, Y.-J., Wang, L., Liu, C., Tang, Y., Li, M., Xiao, X., Yang, X., Zhao, L., Mai, Z., and Fan, R.
\newblock Toward agentic robotics: A large-scale study of harness design for robot-use agents.
\newblock \emph{arXiv preprint arXiv:2611.34778}, 2026.
\newblock URL \url{https://arxiv.org/abs/2611.34778}.

\bibitem[Li et~al.(2026)Li, Ye, and Xie]{preflight}
Li, D., Ye, Z., and Xie, Y.
\newblock {PreFlight}: Agent review and inference-time guidance for frozen vision-language-action policies.
\newblock \emph{arXiv preprint arXiv:2612.12919}, 2026.
\newblock URL \url{https://arxiv.org/abs/2612.12919}.

\bibitem[Li et~al.(2025)Li, Deng, Zhang, Jang, Memmel, Yu, Garrett, Ramos, Fox, Li, Gupta, and Goyal]{hamster}
Li, Y., Deng, Y., Zhang, J., Jang, J., Memmel, M., Yu, R., Garrett, C.~R., Ramos, F., Fox, D., Li, A., Gupta, A., and Goyal, A.
\newblock {HAMSTER}: Hierarchical action models for open-world robot manipulation.
\newblock \emph{arXiv preprint arXiv:2502.05485}, 2025.
\newblock URL \url{https://arxiv.org/abs/2502.05485}.

\bibitem[Liang et~al.(2023)Liang, Huang, Xia, Xu, Hausman, Ichter, Florence, and Zeng]{codeaspolicies}
Liang, J., Huang, W., Xia, F., Xu, P., Hausman, K., Ichter, B., Florence, P., and Zeng, A.
\newblock Code as policies: Language model programs for embodied control.
\newblock In \emph{IEEE International Conference on Robotics and Automation (ICRA)}, pp.\  9493--9500, 2023.
\newblock \doi{10.1109/ICRA48891.2023.10160591}.
\newblock URL \url{https://arxiv.org/abs/2209.07753}.

\bibitem[Lin et~al.(2025)Lin, Chen, Liew, Chen, Li, Shi, Feng, and Kang]{lin2025depthanything3}
Lin, H., Chen, S., Liew, J.~H., Chen, D.~Y., Li, Z., Shi, G., Feng, J., and Kang, B.
\newblock {Depth Anything 3}: Recovering the visual space from any views.
\newblock \emph{arXiv preprint arXiv:2511.10647}, 2025.
\newblock URL \url{https://arxiv.org/abs/2511.10647}.

\bibitem[Liu et~al.(2026)Liu, Ye, Zhou, Huang, Liang, Lin, and Liang]{nextmanip}
Liu, J., Ye, K., Zhou, J., Huang, Y., Liang, H., Lin, K.-Y., and Liang, J.
\newblock {Next-Manip}: On-demand agent--policy collaboration for robotic manipulation.
\newblock \emph{arXiv preprint arXiv:2611.32533}, 2026.
\newblock URL \url{https://arxiv.org/abs/2611.32533}.

\bibitem[{NVIDIA et al.}(2026)]{gr00t2}
{NVIDIA et al.}
\newblock {GR00T 2}: Scaling robot foundation models for generalization, dexterity, and adaptation.
\newblock Whitepaper, NVIDIA, 2026.
\newblock URL \url{https://research.nvidia.com/labs/gear/gr00t-2/assets/gr00t2_whitepaper.pdf}.

\bibitem[{OpenAI}(2026)]{openaiAstraPricing}
{OpenAI}.
\newblock {GPT-6.3 Astra}: Model and {API} pricing, 2026.
\newblock URL \url{https://developers.openai.com/api/docs/models/gpt-6.3-astra}.
\newblock Standard short-context rates. Accessed December 15, 2026.

\bibitem[Park et~al.(2026)Park, Kim, In, and Park]{howlevelvla}
Park, S., Kim, W., In, Y., and Park, C.
\newblock Do {VLAs} really follow instructions? diagnosing how-level instruction following in vision-language-action models.
\newblock \emph{arXiv preprint arXiv:2610.21251}, 2026.
\newblock URL \url{https://arxiv.org/abs/2610.21251}.

\bibitem[{PyRUA-Lean Contributors}(2026)]{pyruarsi}
{PyRUA-Lean Contributors}.
\newblock {PyRUA-RSI} on {RoboDojo}: Evaluation seed 0.
\newblock Project evaluation report, 2026.
\newblock URL \url{https://github.com/DAGroup-PKU/PyRUA-Lean/blob/main/integrations/xpolicylab/evaluation/robodojo_summary_rsi.md}.

\bibitem[{RoboDojo Committee}(2026)]{robodojoAgentRules}
{RoboDojo Committee}.
\newblock {RoboDojo} agent track rules, 2026.
\newblock URL \url{https://robodojo-benchmark.com/leaderboard/protocol?lang=en}.
\newblock Accessed December 15, 2026.

\bibitem[{RoboDojo Team}(2026)]{robodojo2026dec}
{RoboDojo Team}.
\newblock {RoboDojo} simulation and agent leaderboards, 2026.
\newblock URL \url{https://robodojo-benchmark.com/leaderboard?bench=sim}.
\newblock Sim, Agent, and Agent* panels. Snapshot of December 14, 2026.

\bibitem[{Roboscience Team}(2026)]{roboscience2026ft7}
{Roboscience Team}.
\newblock {BennuFork RD Depth FT7}: {RoboDojo} multi-view metric depth.
\newblock ModelScope checkpoint and model card, 2026.
\newblock URL \url{https://modelscope.cn/models/zzyroboscience/bennufork-rd-depth-ft7}.
\newblock Updated October 27, 2026. Accessed December 15, 2026.

\bibitem[Si et~al.(2026)Si, Bi, Yang, Ni, Huang, Wang, Jiang, Zhang, Ruan, Zhang, Wang, Li, Feng, Dong, and Zhou]{pyrua_lean}
Si, R., Bi, J., Yang, S., Ni, R., Huang, W., Wang, Q., Jiang, S., Zhang, Y., Ruan, F., Zhang, K., Wang, D., Li, X., Feng, H., Dong, Z., and Zhou, D.
\newblock Fewer tokens, better action: {GPT-6 Astra} robot agents with 14\% higher success rate but 65\% fewer tokens.
\newblock \emph{arXiv preprint arXiv:2610.01939}, 2026.
\newblock URL \url{https://arxiv.org/abs/2610.01939}.

\bibitem[Su et~al.(2026)Su, Zheng, Yan, Yi, Zhang, and Wang]{gptaspolicy}
Su, J., Zheng, Y., Yan, M., Yi, L., Zhang, Z., and Wang, H.
\newblock {GPT 6 Astra} as an embodied policy.
\newblock Technical report and code, 2026.
\newblock URL \url{https://github.com/anonymous-report-421/GPT-as-Policy}.

\bibitem[Sundaralingam et~al.(2023)Sundaralingam, Hari, Fishman, Garrett, {Van Wyk}, Blukis, Millane, Oleynikova, Handa, Ramos, Ratliff, and Fox]{curobo}
Sundaralingam, B., Hari, S. K.~S., Fishman, A., Garrett, C., {Van Wyk}, K., Blukis, V., Millane, A., Oleynikova, H., Handa, A., Ramos, F., Ratliff, N., and Fox, D.
\newblock {cuRobo}: Parallelized collision-free minimum-jerk robot motion generation.
\newblock \emph{arXiv preprint arXiv:2310.17274}, 2023.
\newblock URL \url{https://arxiv.org/abs/2310.17274}.

\bibitem[Wang et~al.(2026{\natexlab{a}})Wang, Bi, Jiang, Si, Huang, Chen, Li, Li, Li, and Zhou]{pyrua_real}
Wang, Q., Bi, J., Jiang, S., Si, R., Huang, W., Chen, K., Li, J., Li, L., Li, X., and Zhou, D.
\newblock {PyRUA-REAL}: Robot exploration and adaptive learning through {RSI} in the real world.
\newblock \emph{arXiv preprint arXiv:2611.06768}, 2026{\natexlab{a}}.
\newblock URL \url{https://arxiv.org/abs/2611.06768}.

\bibitem[Wang et~al.(2026{\natexlab{b}})Wang, Dang, Shi, Gao, Yin, Tam, Liu, Wang, Lu, Zhang, Cong, and Yao]{justrua}
Wang, Z., Dang, Y., Shi, X., Gao, M., Yin, C., Tam, S., Liu, H., Wang, Y., Lu, Y., Zhang, S., Cong, X., and Yao, Y.
\newblock {JustRUA}: A controlled study of {GPT-6} robot-use agents.
\newblock \emph{arXiv preprint arXiv:2611.16009}, 2026{\natexlab{b}}.
\newblock URL \url{https://arxiv.org/abs/2611.16009}.

\bibitem[Wulff \& Cangelosi(2026)Wulff and Cangelosi]{languagegrounding}
Wulff, T. and Cangelosi, A.
\newblock Do vision-language-action models understand instructions? a mechanistic interpretability study on language grounding.
\newblock \emph{arXiv preprint arXiv:2610.10178}, 2026.
\newblock URL \url{https://arxiv.org/abs/2610.10178}.

\bibitem[{X Square Robot}(2026)]{walloss}
{X Square Robot}.
\newblock {WALL-OSS 1.0 Lite}: {RoboDojo}.
\newblock Hugging Face model card and model release, 2026.
\newblock URL \url{https://huggingface.co/x-square-robot/wall-oss-1.0-lite-robodojo}.
\newblock Accessed November 23, 2026.

\bibitem[Xu et~al.(2026)Xu, Qi, Tan, Ding, Wu, Xia, Xi, and Li]{xu2026observation}
Xu, H., Qi, G., Tan, H., Ding, Y., Wu, L., Xia, S., Xi, Y., and Li, Y.
\newblock Observation-guided coordination of geometry and local {VLA} policies for long-horizon manipulation.
\newblock \emph{arXiv preprint arXiv:2612.12633}, 2026.
\newblock URL \url{https://arxiv.org/abs/2612.12633}.

\bibitem[Yang et~al.(2026)Yang, Khetan, and Zhang]{astranomy}
Yang, J.~X., Khetan, A., and Zhang, S.
\newblock Astranomy: An empirical study of {GPT-6 Astra} as a native robot policy.
\newblock In \emph{Conference on Robot Learning, Late-Breaking Results}, 2026.
\newblock URL \url{https://research.nvidia.com/labs/srl/projects/astranomy/}.

\bibitem[Ye et~al.(2026)Ye, Ge, Zheng, Gao, Yu, Kurian, Indupuru, Tan, Zhu, Xiang, Malik, Lee, Liang, Ranawaka, Gu, Xu, Wang, Hu, Narayan, Bjorck, Wang, Kim, Niu, Zheng, Xie, Wu, Wang, Julian, Xu, Du, Chebotar, Reed, Kautz, Zhu, Fan, and Jang]{dreamzero}
Ye, S., Ge, Y., Zheng, K., Gao, S., Yu, S., Kurian, G., Indupuru, S., Tan, Y.~L., Zhu, C., Xiang, J., Malik, A., Lee, K., Liang, W., Ranawaka, N., Gu, J., Xu, Y., Wang, G., Hu, F., Narayan, A., Bjorck, J., Wang, J., Kim, G., Niu, D., Zheng, R., Xie, Y., Wu, J., Wang, Q., Julian, R., Xu, D., Du, Y., Chebotar, Y., Reed, S., Kautz, J., Zhu, Y., Fan, L.~J., and Jang, J.
\newblock World action models are zero-shot policies.
\newblock \emph{arXiv preprint arXiv:2602.15922}, 2026.
\newblock URL \url{https://arxiv.org/abs/2602.15922}.

\bibitem[Zhang et~al.(2026)Zhang, Meng, Xie, Long, Chen, Zhang, Zheng, and Lu]{rart}
Zhang, C., Meng, S., Xie, Y., Long, X., Chen, Z., Zhang, W., Zheng, S., and Lu, Z.
\newblock {RA-RT}: Robot agents in real time via learned asynchronous skill scheduling.
\newblock \emph{arXiv preprint arXiv:2611.40946}, 2026.
\newblock URL \url{https://arxiv.org/abs/2611.40946}.

\bibitem[Zhao et~al.(2026)Zhao, Ye, Bao, Lin, Shen, Luo, Xie, and Zhang]{interactvla}
Zhao, C., Ye, Z., Bao, S., Lin, Y., Shen, H., Luo, Y., Xie, Y., and Zhang, J.
\newblock {InteractVLA}: Turning {VLAs} into interactive tools for agentic robotic manipulation.
\newblock \emph{arXiv preprint arXiv:2611.22584}, 2026.
\newblock URL \url{https://arxiv.org/abs/2611.22584}.

\bibitem[Zheng et~al.(2024)Zheng, Liang, Huang, Gao, Daum{\'e}~III, Kolobov, Huang, and Yang]{tracevla}
Zheng, R., Liang, Y., Huang, S., Gao, J., Daum{\'e}~III, H., Kolobov, A., Huang, F., and Yang, J.
\newblock {TraceVLA}: Visual trace prompting enhances spatial-temporal awareness for generalist robotic policies.
\newblock \emph{arXiv preprint arXiv:2412.10345}, 2024.
\newblock URL \url{https://arxiv.org/abs/2412.10345}.

\bibitem[Zhou et~al.(2025)Zhou, Su, Chi, Zhang, Wang, Huang, Sheng, and Wang]{codeasmonitor}
Zhou, E., Su, Q., Chi, C., Zhang, Z., Wang, Z., Huang, T., Sheng, L., and Wang, H.
\newblock Code-as-monitor: Constraint-aware visual programming for reactive and proactive robotic failure detection.
\newblock In \emph{Proceedings of the IEEE/CVF Conference on Computer Vision and Pattern Recognition (CVPR)}, pp.\  6919--6929, 2025.
\newblock \doi{10.1109/CVPR52734.2025.00649}.
\newblock URL \url{https://arxiv.org/abs/2412.04455}.

\bibitem[Zitkovich et~al.(2023)Zitkovich, Yu, Xu, Xu, Xiao, Xia, Wu, Wohlhart, Welker, Wahid, Vuong, Vanhoucke, Tran, Soricut, Singh, Singh, Sermanet, Sanketi, Salazar, Ryoo, Reymann, Rao, Pertsch, Mordatch, Michalewski, Lu, Levine, Lee, Lee, Leal, Kuang, Kalashnikov, Julian, Joshi, Irpan, Ichter, Hsu, Herzog, Hausman, Gopalakrishnan, Fu, Florence, Finn, Dubey, Driess, Ding, Choromanski, Chen, Chebotar, Carbajal, Brown, Brohan, Arenas, and Han]{rt2}
Zitkovich, B., Yu, T., Xu, S., Xu, P., Xiao, T., Xia, F., Wu, J., Wohlhart, P., Welker, S., Wahid, A., Vuong, Q., Vanhoucke, V., Tran, H., Soricut, R., Singh, A., Singh, J., Sermanet, P., Sanketi, P.~R., Salazar, G., Ryoo, M.~S., Reymann, K., Rao, K., Pertsch, K., Mordatch, I., Michalewski, H., Lu, Y., Levine, S., Lee, L., Lee, T.-W.~E., Leal, I., Kuang, Y., Kalashnikov, D., Julian, R., Joshi, N.~J., Irpan, A., Ichter, B., Hsu, J., Herzog, A., Hausman, K., Gopalakrishnan, K., Fu, C., Florence, P., Finn, C., Dubey, K.~A., Driess, D., Ding, T., Choromanski, K.~M., Chen, X., Chebotar, Y., Carbajal, J., Brown, N., Brohan, A., Arenas, M.~G., and Han, K.
\newblock {RT-2}: Vision-language-action models transfer web knowledge to robotic control.
\newblock In \emph{Conference on Robot Learning}, volume 229 of \emph{Proceedings of Machine Learning Research}, pp.\  2165--2183. PMLR, 2023.
\newblock URL \url{https://proceedings.mlr.press/v229/zitkovich23a.html}.

\end{thebibliography}
\end{document}